\documentclass{article}

\usepackage[preprint]{neurips_2019}
\makeatletter
\renewcommand{\@notice}{}
\makeatother

\usepackage{subcaption}
\usepackage[utf8]{inputenc}
\usepackage[T1]{fontenc}
\PassOptionsToPackage{hyphens}{url}
\usepackage{hyperref}
\usepackage{url}
\usepackage{booktabs}
\usepackage{amsfonts}
\usepackage{nicefrac}
\usepackage{microtype}
\usepackage{graphicx}
\usepackage{xcolor}
\usepackage{amsmath}
\usepackage{adjustbox}
\usepackage{float}
\usepackage[moderate]{savetrees}
\usepackage{placeins}
\usepackage{tikz}
\usepackage{pgfplots}
\pgfplotsset{compat=1.17}

\graphicspath{{figures/}}

\newcommand{\silu}{\mathrm{silu}}
\newcommand{\x}{$\times$}

\title{
  Spartan: An IO-Aware Block-Sparse Kernel for Transformer MLP Inference on A100 and H100 }

\author{
  Nadim Isaac \\
  Stanford University \\
  \texttt{nadisaac@stanford.edu}
  \And
  Nikhil Raman\thanks{Work done while at Stanford University.} \\
  Stanford University \\
  \texttt{nikhil.raman93@gmail.com}
}

\begin{document}

\maketitle

\begin{abstract}
Sparse weight matrices can reduce the cost of a transformer's multi-layer perceptron (MLP), which accounts for most of the parameters in the models we study. However, zeroing weights alone does not make the model faster, because dense kernels still process the zeroed weights. We present Spartan, an IO-aware block-sparse matrix-multiplication kernel in Triton for Swish-Gated Linear Unit (SwiGLU) MLPs. Spartan packs retained weight blocks contiguously, skips pruned blocks, and fuses the gate and up projections, SiLU activation, and element-wise multiplication into a single kernel launch. Relative to a dense MLP baseline, Spartan improves Qwen3-8B batch-1 decode throughput by 21--40\% on an H100 and 33--57\% on an A100 at 50--80\% MLP sparsity, while reducing peak GPU memory use by up to 53\%. At 50\% sparsity, it is faster than NVIDIA's 2:4 sparse method on the tested batch-1 decode projections. For the tested prefill matrix multiplications with block sizes 64 and 128, Spartan is faster than the full-width dense baseline at 50\% and 80\% sparsity, but slower than the reduced-width dense MLP. However, in a separate equal-budget Qwen3-1.7B accuracy experiment at 50\% sparsity, 2:4 and whole-neuron pruning achieve lower WikiText-2 perplexity than block pruning after 8M recovery tokens.
\end{abstract}

\section{Introduction}
Multi-layer perceptron (MLP) layers contain a large fraction of a transformer's parameters. Swish-Gated Linear Unit (SwiGLU) MLPs hold approximately 61\% of Qwen3-1.7B's parameters~\cite{yang2025qwen3technicalreport}. At 16 bits per weight, they account for about 61\% of the model's weight bytes. Pruning these weights could improve efficiency, but simply setting weights to zero does not make the model faster.

Modern matrix multiplication kernels compute the output in blocks, reading corresponding blocks of the inputs to maximize data reuse. If some weights are zero, standard dense routines still read and process them. As Dao et al. note, sparse MLPs can therefore be memory-bound, and an IO-aware implementation could help realize the efficiency potential of sparsity~\cite{dao2022flashattentionfastmemoryefficientexact}.

The benefit of skipping weight reads depends on the stage of inference. During prefill, the model processes prompt tokens together and reuses weights across many tokens. In this stage, the arithmetic is often the main cost. During decode, the model generates one new token per sequence at each step. At small batch sizes, it performs relatively little arithmetic for each weight it reads. Reading weights can therefore account for much of the time spent in the MLPs, especially in larger models. 

We present Spartan, an IO-aware block-sparse SwiGLU MLP forward kernel. In block-sparse matrices, weights are kept or removed in blocks. Like prior block-sparse matrix multiplication implementations~\cite{tillet_2020_torchblocksparse}, Spartan stores and processes only the kept blocks. This reduces the weight data the kernel needs to read. We study when this IO-awareness translates into faster inference and how the choice of hardware, model size and block size affects performance. The following are Spartan's key features:

\begin{itemize}
    \item \textbf{IO-aware forward kernel.} Spartan decouples the size of the sparsity blocks from the size of the compute tiles. With small blocks, the kernel can take larger steps in the reduction loop, reducing loop overhead. With large blocks, it can divide the output into narrower tiles to limit the number of partial sums held in registers, the fast but limited GPU storage. During small-batch decode, it can also split the work across more GPU programs to reduce idle time. Spartan also prefetches the next step's block indices to reduce the time spent waiting for them.
    \item \textbf{Single kernel launch for gate, up and activation of SwiGLU.} The gate and up projections use the same input. In Spartan, their weights also share the same sparse layout. This allows the kernel to compute both projections and apply the activation in one launch, reducing the number of launches per MLP from four to two.
\end{itemize}

We find that Spartan's largest decode gains occur at small batch sizes. On the H100, it improves Qwen3-8B batch-1 decode throughput over the full-width dense baseline by 21\% at 50\% sparsity and by 40\% at 80\% sparsity. On the A100, the decode throughput gains are 33\% and 57\%, respectively. A reduced-width dense MLP with the same weight budget achieves similar decode throughput in our tests.

For the prefill products we test, Spartan can also run faster than the full-width dense baseline. But its performance depends on the block size and the hardware. The reduced-width dense MLP remains faster on the tested prefill products. The comparison with NVIDIA's 2:4 sparse method depends on the GPU and block size.

Pruning can also reduce model accuracy. In a separate Qwen3-1.7B experiment, we compare block pruning with 2:4 sparsity and whole-neuron pruning at the same sparsity and recovery budget. After 8M recovery tokens, both controls achieve lower perplexity than block pruning. However, we find that the block-pruned model's perplexity continues to improve as we increase the recovery budget to 131M tokens, motivating further research in accuracy recovery for block-sparse pruning. 

\section{Related Work}

\paragraph{Data movement and IO-awareness.} Ivanov et al. showed that fusing operations and choosing data layouts that improve reuse can reduce data movement and speed up Transformer training~\cite{ivanov2021datamovementneedcase}. Dao et al. applied a similar idea to self-attention, computing it in blocks to reduce high-bandwidth memory (HBM) accesses~\cite{dao2022flashattentionfastmemoryefficientexact}. Spartan follows their approach by skipping the reads of the pruned weights and fusing the gate and up projections, which share the same input.

\paragraph{Block-sparse matrix multiplication.} Tillet's \textit{torch-blocksparse}~\cite{tillet_2020_torchblocksparse} stores the kept blocks contiguously and uses a lookup table to find the corresponding blocks of the dense input. Spartan builds on this approach. Its forward kernel can take reduction steps that span multiple sparsity blocks or divide an output block column into narrower tiles. These changes let Spartan reduce loop overhead for small blocks and limit register use for large blocks. For SwiGLU, Spartan uses the shared gate and up layout to compute both projections and the activation in one launch.

Gale et al. express mixture-of-experts (MoE) layers as block-sparse operations in an approach that builds on Tillet's routine and supports multiple sparse layouts~\cite{gale2022megablocksefficientsparsetraining}.

\paragraph{Other accelerated sparsity.} Mishra et al. presented a 2:4 sparsity pattern that keeps two weights in each group of four. NVIDIA Ampere GPUs support accelerated operations on this pattern through libraries such as cuSPARSELt~\cite{mishra2021acceleratingsparsedeepneural, bai_2023_structuredsparsity, cuSPARSELt}. We compare Spartan with this 2:4 method.

Liu et al. showed that input-dependent subsets of a dense LLM's attention heads and MLP neurons can approximate its output. Their method reduced latency while maintaining quality in their experiments~\cite{liu2023dejavucontextualsparsity}. Their method selects a different subnetwork for each input using a classifier, while Spartan uses the same block layout. 

\paragraph{Pruning and recovery.} Sun et al. introduced \textit{Wanda}, a weight pruning method based on the element-wise product of the magnitude of the weight and the norm of the input activations of calibration data~\cite{sun2024simpleeffectivepruningapproach}. Frantar et al. devised \textit{SparseGPT}, a pruning algorithm that refits the kept weights to reduce the error between dense and pruned layer outputs~\cite{frantar2023sparsegptmassivelanguagemodels}. We adapt these methods for block pruning. Following Sreenivas et al., we apply a knowledge distillation recipe to recover accuracy after pruning~\cite{sreenivas2024llmpruningdistillationpractice}.

\paragraph{Quantization.} Weight quantization methods such as GPTQ reduce the number of bits stored per weight~\cite{frantar2023gptqaccurateposttrainingquantization}. Spartan instead reduces the number of stored weights and skips the arithmetic for pruned blocks. We use 16-bit weights throughout.

\section{Cost analysis}
\label{ref:cost}

\subsection{Preliminaries}

Williams et al. described a computational model that they called the Roofline Model to identify opportunities for kernel optimization. The Roofline model compares the machine's peak floating-point performance $P$ with the product of the operational intensity $I$, defined as the operations per byte of DRAM traffic, and the machine's peak memory bandwidth $B$~\cite{10.1145/1498765.1498785}. If $P/B$, also known as the balance point, is greater than the intensity $I$, the computation is memory-bound, while if $P/B < I$, the computation is compute-bound.

We focus on two GPUs: NVIDIA's A100 80GB SXM4 and H100 80GB SXM. The former has a peak 16-bit tensor-core throughput of 312 TFLOP/s and an HBM bandwidth of 2.039 TB/s~\cite{nvidia2021a100datasheet}. Its balance point is therefore approximately 153 FLOP/byte. The latter has a peak 16-bit tensor-core throughput of 989 TFLOP/s and an HBM bandwidth of 3.35 TB/s~\cite{nvidia2024h100datasheet}. Its balance point is therefore approximately 295 FLOP/byte. 

Now to assess whether a given matrix product is compute-bound or memory-bound, we just need to calculate its operational intensity. For a matrix product $Y = XW$ where $Y$ is an $M \times N$ matrix, $X$ is an $M \times K$ matrix and $W$ is a $K \times N$ matrix, the total number of operations is $MNK$ multiplications and $MN(K-1)$ additions, or approximately $2MNK$ FLOPs. Reading each input once and writing the output once transfers $MK + KN + MN$ elements. If each element occupies 2 bytes of memory, the total number of bytes read or written is $2(MK + KN + MN)$. Therefore, the operational intensity of the matrix product is 

\begin{equation}
  I(M) \;=\; \frac{MKN}{MK + KN + MN} \quad \text{FLOP per byte.}
  \label{eq:intensity}
\end{equation}

Equation~\ref{eq:intensity} assumes that each input is read once from high bandwidth memory (HBM) and the output is written once to HBM. In practice, the GPU can cache data in its L2 cache as it reads from HBM. The multiprocessors can then read the same data from L2 without fetching it from HBM again. L2 bandwidth describes how much data the cache can supply to the multiprocessors per second. When many token rows reuse the weights, the rate of these repeated L2 reads can also limit performance.

\subsection{Inference stages}

As previously described, LLM inference consists of two stages: prefill and decode. During the prefill stage, the entire batch of input sequences is processed at once. For our chosen batch size and prompt length settings for prefill, 8192 tokens are processed during this stage. This fixes $M=8192$. For the Qwen3-1.7B gate projection, the model size fixes $K=2048$ and $N=6144$. The operational intensity of this projection is approximately 1,300 FLOP/byte, which is many times higher than the balance points of both the A100 and the H100.

During the decode stage, tokens are processed autoregressively. For a batch size of 1, the operational intensity is approximately 1 FLOP/byte, which is much lower than the balance points of the two machines. The model therefore predicts a memory bandwidth limit for these projections. But whether decode is in fact memory-bound depends on the model. Qwen3-8B has roughly 16.4 GB of weights, of which about 10.9 GB are in the MLPs. At peak HBM bandwidth, reading the MLP weights once would take about 5.3 ms on the A100 and 3.3 ms on the H100. These estimates help explain why weight reads can dominate decode for the 8B model. For Qwen3-1.7B, streaming all 3.4 GB of weights would take about 1 ms on the H100. Our batch-1 decode throughput corresponds to about 4.9 ms per token (Table~\ref{tab:decode1p7b}). We hypothesize that kernel launches and other fixed costs account for a larger share of runtime at this smaller model size.

\section{Approach}
\label{ref:approach}

\subsection{Spartan's block-sparse kernel}
\label{sec:kernel}

\paragraph{Storage.} Spartan stores the kept blocks of the block-sparse weight matrix contiguously in an array called \texttt{vals}, with three flat arrays \texttt{idx}, \texttt{bid} and \texttt{ptr}, which can be used to reconstruct the original matrix. \texttt{idx} contains the block-row indices of the kept blocks of each column, \texttt{bid} contains the corresponding block's position in \texttt{vals}, and \texttt{ptr} contains the ranges of entries in \texttt{idx} and \texttt{bid} for each block column. 

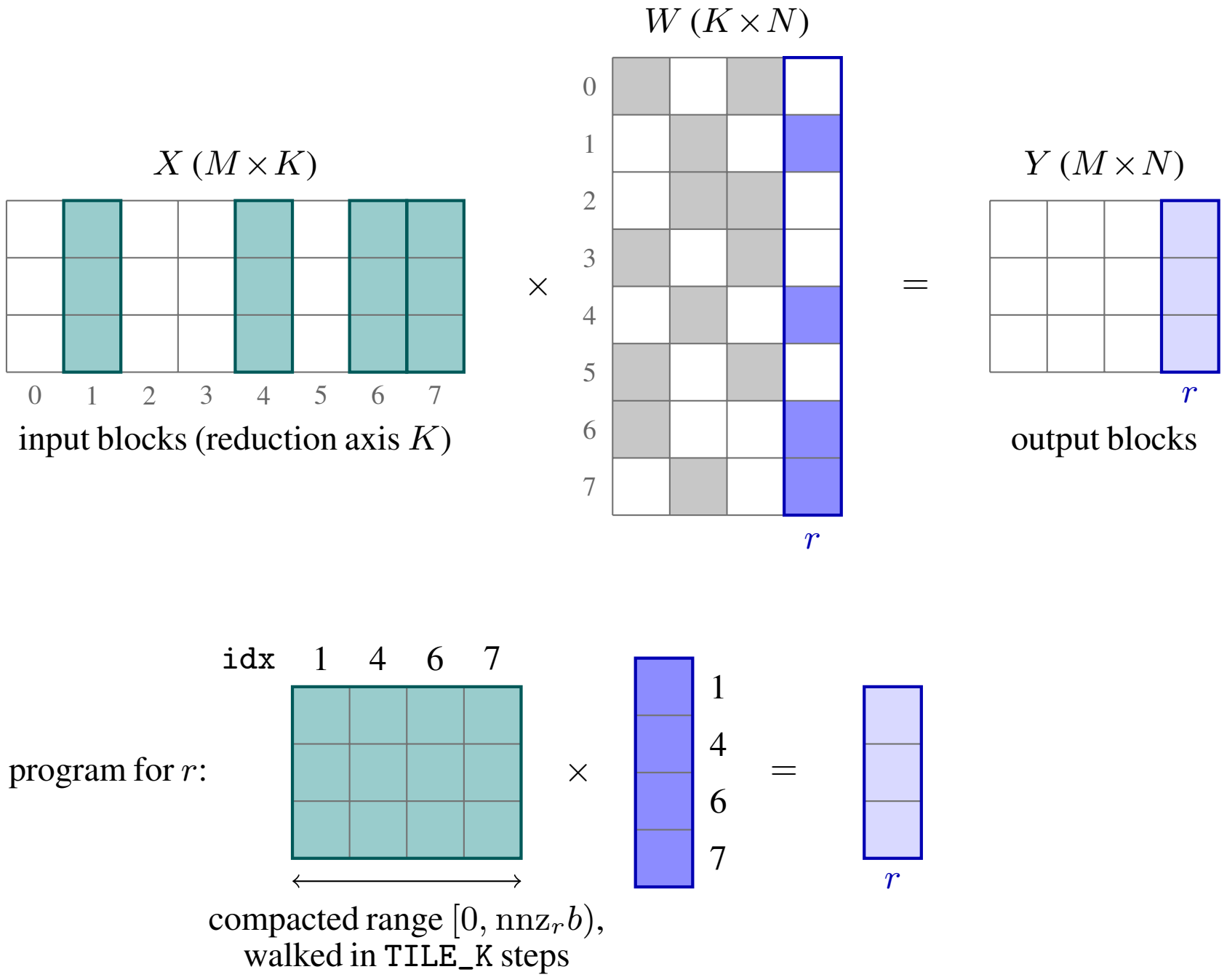
\begin{figure}[H]
  \centering
  \begin{tikzpicture}[x=0.52cm,y=0.52cm,font=\footnotesize]
    \foreach \k in {1,4,6,7} \fill[teal!40] (\k,-2.5) rectangle ++(1,-3);
    \draw[black!55,step=1,yshift=0.5*0.52cm] (0,-3) grid (8,-6);
    \foreach \k in {1,4,6,7} \draw[thick,teal!70!black] (\k,-2.5) rectangle ++(1,-3);
    \node[anchor=south] at (4,-2.4) {$X$ ($M \times K$)};
    \foreach \k in {0,...,7} \node[black!60] at (\k+0.5,-5.9) {\scriptsize\k};
    \node[anchor=north,align=center] at (4,-6.2) {input blocks (reduction axis $K$)};
    \node at (9.3,-4) {$\times$};
    \begin{scope}[shift={(10.6,0)}]
      \foreach \c/\rows in {0/{0,3,5,6},1/{1,2,4,7},2/{0,2,3,5},3/{1,4,6,7}} {
        \foreach \k in \rows {
          \ifnum\c=3
            \fill[blue!45] (\c,-\k) rectangle ++(1,-1);
          \else
            \fill[black!22] (\c,-\k) rectangle ++(1,-1);
          \fi
        }
      }
      \draw[black!55,step=1] (0,0) grid (4,-8);
      \draw[thick,blue!70!black] (3,0) rectangle (4,-8);
      \node[anchor=south] at (2,0.1) {$W$ ($K \times N$)};
      \node[blue!70!black] at (3.5,-8.45) {$r$};
      \foreach \k in {0,...,7} \node[black!60] at (-0.4,-\k-0.5) {\scriptsize\k};
    \end{scope}
    \node at (15.9,-4) {$=$};
    \begin{scope}[shift={(17.2,0)}]
      \fill[blue!15] (3,-2.5) rectangle ++(1,-3);
      \draw[black!55,step=1,yshift=0.5*0.52cm] (0,-3) grid (4,-6);
      \draw[thick,blue!70!black] (3,-2.5) rectangle ++(1,-3);
      \node[anchor=south] at (2,-2.4) {$Y$ ($M \times N$)};
      \node[blue!70!black] at (3.5,-5.9) {$r$};
      \node[anchor=north,align=center] at (2,-6.2) {output blocks};
    \end{scope}
    \begin{scope}[shift={(0,-10.5)}]
      \node[anchor=west,align=left] at (-0.2,-2) {program for $r$:};
      \foreach \s in {0,1,2,3} \fill[teal!40] (\s+5,-0.5) rectangle ++(1,-3);
      \draw[black!55,step=1,yshift=0.5*0.52cm] (5,-1) grid (9,-4);
      \draw[thick,teal!70!black] (5,-0.5) rectangle (9,-3.5);
      \foreach \s/\v in {0/1,1/4,2/6,3/7} \node at (\s+5.5,0) {\v};
      \node[anchor=east] at (4.95,0) {\texttt{idx}};
      \draw[<->] (5,-3.9) -- (9,-3.9);
      \node[anchor=north,align=center] at (7,-4.05) {compacted range $[0,\ \mathrm{nnz}_r\, b)$,\\
      walked in \texttt{TILE\_K} steps};
      \node at (10,-2) {$\times$};
      \foreach \s in {0,1,2,3} \fill[blue!45] (11,-\s) rectangle ++(1,-1);
      \draw[black!55,step=1] (11,0) grid (12,-4);
      \draw[thick,blue!70!black] (11,0) rectangle (12,-4);
      \foreach \s/\v in {0/1,1/4,2/6,3/7} \node at (12.45,-\s-0.5) {\v};
      \node at (13.6,-2) {$=$};
      \fill[blue!15] (15,-0.5) rectangle ++(1,-3);
      \draw[black!55,step=1,yshift=0.5*0.52cm] (15,-1) grid (16,-4);
      \draw[thick,blue!70!black] (15,-0.5) rectangle (16,-3.5);
      \node[blue!70!black] at (15.5,-3.9) {$r$};
    \end{scope}
  \end{tikzpicture}
  \caption{An illustration of how Spartan computes a column block $r$ of the output $Y = XW$. The cells in the matrices represent $b \times b$ blocks. The kept blocks of $W$ in column block $r$ have been highlighted, as have the associated column blocks of $X$. This illustration is complemented by the explanation in Section \ref{ref:approach}.}
  \label{fig:layout}
\end{figure}

\paragraph{IO-aware forward pass.} As depicted in Figure~\ref{fig:layout}, during the forward pass, Spartan computes a block column $r$ of the output by creating a view of the kept blocks in the corresponding block column of $W$ as one compacted $(\mathrm{nnz}_r b) \times b$ matrix, where $\mathrm{nnz}_r$ is the number of kept blocks in column $r$ and $b$ is the block size. The kernel processes the compacted matrix in steps of $T_K$. For each position $k$ in the compacted reduction range, it finds the corresponding column of $X$ using
\begin{equation}
    \texttt{idx}[\texttt{ptr}[r] + \lfloor k/b \rfloor]\,b
    + (k \bmod b).
\end{equation} Each GPU program computes a tile of size $T_M \times T_N$ of the output block column $r$, where $T_M$ is the height of the output tile and $T_N \leq b$ is its width. It then multiplies the matched columns of $X$ with the compacted view of the block column of $W$ in chunks of size $T_K$ and accumulates the result into $r$. In Spartan, $T_K$ is decoupled from $b$, and therefore one step in the reduction loop can cover multiple kept blocks. $T_M$ and $T_N$ determine how many rows and columns of the output each program computes.

As mentioned, each GPU program computes a $T_M \times T_N$ tile. Without splitting along the reduction dimension, the matrix multiplication operation would require a total of $\left\lceil \frac{M}{T_M}\right\rceil \frac{N}{T_N}$ programs. During small-batch decode ($M \leq 16$), Spartan sets $T_M = 16$. Spartan would therefore spawn $\frac{N}{T_N}$ programs. If the number of programs is much smaller than the number of available GPU multiprocessors, the remaining multiprocessors would be left idle. In this scenario, Spartan can create more work by either setting $T_N < b$ to split the output columns or spawning multiple programs to compute the reduction for the same output tile. In the latter case, the programs use atomic additions to accumulate partial sums in an FP32 buffer before the result is cast to the output precision. The fused gate and up kernel uses direct stores because the activation requires both completed sums.

\paragraph{Index prefetch.} Spartan prefetches the block indices of the next step in the reduction loop at the previous step. This gives the GPU the opportunity to load the indices of the next step while performing the arithmetic operations of the previous step, reducing the time spent waiting for the indices at the next step.

\paragraph{Cache eviction policy.} For $M\leq16$, Spartan marks streamed weight loads with the \texttt{evict\_first} hint to favor retention of input activations that other output tiles may reuse in L2.

\paragraph{Tiles and auto-tuning.} Each GPU program computes a $T_M \times T_N$ output tile, processing the kept weights in steps of size $T_K$ along the reduction dimension. The optimal values of $T_M$, $T_N$ and $T_K$ depend on the matrix dimensions, which depend on model size and the input size, the sparsity block size $b$ and the GPU. Following Tillet's approach in \textit{torch-blocksparse}~\cite{tillet_2020_torchblocksparse}, we use the Triton auto-tuner to measure several configurations and select the fastest. 

We require $T_N \leq b$, because the sparse layout of adjacent block columns of $W$ may differ. Each output tile requires $T_M T_N$ partial sums, which the program accumulates in registers, the GPU's fast but limited storage for values used by each thread. We discard configurations with more than 128 estimated accumulator values per thread. This limit leaves room for indices, pointers and other values. We estimate the number of values per thread as $T_M T_N/(32\,\mathrm{num\_warps})$, or twice this amount when the program holds both gate and up accumulators. Actual register use also depends on how the compiler lays out the values and on the other data the program needs. For $M\leq16$, the auto-tuner varies $T_K$ and $T_N$ with $T_M=16$ and four warps. At decode batch sizes 32 and 64, Spartan uses the general matrix multiplication path with $T_M=64$ and split-$K$ disabled.

\paragraph{Effect of block size.} Smaller sparsity blocks allow finer-grained pruning and can better preserve model accuracy. But they also limit how much work the GPU can do for each byte it loads. As mentioned, each program computes an output tile of width $T_N \leq b$. At each reduction step, a program reads $T_M T_K$ elements of $X$ and $T_K T_N$ elements of $W$ to perform $2T_M T_N T_K$ FLOPs. The partial sums remain in registers across steps. With 16-bit elements, the operational intensity per step, counting only operand reads from L2, is
\begin{equation}
I_{\mathrm{tile}} =
\frac{T_M T_N}{T_M + T_N}
< T_N \leq b~~\text{FLOPs per byte.}
\label{eq:tile-intensity}
\end{equation}
Smaller blocks therefore place a tighter bound on the L2 intensity of each tile in Spartan's tiling scheme.

\subsection{Fused kernel for SwiGLU gate and up projections}
\label{sec:swiglu}

Qwen3 uses SwiGLU MLPs~\cite{yang2025qwen3technicalreport}. SwiGLU MLPs apply two linear transformations to the input and a Swish (SiLU) activation to the first intermediate output before applying a third linear transformation to the element-wise product of the two intermediate outputs~\cite{shazeer2020gluvariantsimprovetransformer}: 
\begin{equation}
  A = XW_g, \qquad U = XW_u, \qquad H = \silu(A) \odot U, \qquad Y = HW_d ,
\end{equation}
where $X$ is the input representation, $d$ is the hidden width, $n$ is the intermediate width, $W_g, W_u \in \mathbb{R}^{d \times n}$ are the gate and up projection matrices, respectively, $W_d \in \mathbb{R}^{n \times d}$ is the down projection matrix, and $\odot$ represents an element-wise product. 

The gate and up projections use the same input $X$. In our design, the two projections share the same sparsity layout. This design choice allows us to compute both with a single kernel launch. At each reduction step, the kernel loads the corresponding columns of $X$ once for the kept blocks of $W_g$ and $W_u$ to compute the tiles of $A$ and $U$. 

The kernel accumulates the gate and up projections separately, then applies SiLU to the gate output and multiplies it by the up output before writing the result to memory. The down projection is computed in a separate kernel launch. In our approach, we thus compute the SwiGLU output with two, rather than four, kernel launches.

\subsection{Baselines}
\label{sec:baselines}

Our primary baseline for runtime comparison is PyTorch's default dense matrix multiplication kernel, which uses NVIDIA's cuBLAS library. To assess the performance differences between cuBLAS and Triton, we implement a dense Triton kernel. 

We additionally compare Spartan with two ways of removing approximately the same number of weights. The first is a dense model that runs on cuBLAS, obtained by pruning entire intermediate neurons from the MLP, reducing the width of the gate, up and down projections. This baseline provides a reference with approximately the same number of parameters as Spartan but with no sparse indexing overhead. At 50\% sparsity, the second uses NVIDIA's 2:4 sparse kernel, which uses NVIDIA's cuSPARSELt library. 

Our GPU correctness tests compare Spartan's outputs with dense references using the same weights and masks. They cover individual and fused projections and use absolute and relative tolerances of $2\times10^{-2}$.

\section{Experiments}

\subsection{Data}

We measure the runtime and throughput of matrix multiplications with 8192 token rows to represent the prefill stage, and with one token row per sequence per step to represent decode. We also measure end-to-end decode throughput using a fixed prompt. We choose block sparsity layouts at random for the main speed benchmarks. 

We perform accuracy-recovery training on FineWeb-Edu, a large corpus of educational web pages filtered from Common Crawl~\cite{penedo2024finewebdatasetsdecantingweb}. We stream data from its \texttt{sample-10BT} subset, which contains approximately 10 billion tokens. For the main comparison, we measure perplexity on 32 windows of 2048 tokens from the unseen WikiText-2 test split (\texttt{wikitext-2-raw-v1}), a standard language-modeling benchmark of curated Wikipedia articles~\cite{merity2016pointersentinelmixturemodels} from a separate corpus, as well as on 32 held-out FineWeb-Edu windows of 2048 tokens.

\subsection{Evaluation method}
\label{sec:method}

\paragraph{Kernel timing.} We compare Spartan with the aforementioned baselines on matrix products of the same shape. GPU clock speed can vary based on power, temperature and utilization~\cite{nvidia2026nvidia_smi}. Moreover, launching kernels from Python can involve overhead. We mitigate these confounding factors by capturing the kernel and the cuBLAS reference in separate CUDA graphs. (CUDA graphs record GPU operations so they can be replayed without needing to launch them from Python.) We warm up the GPU for 400 ms and replay the two graphs in alternation. This process helps measure both implementations under similar clock conditions. We record the GPU timestamps around each replay and report the median runtime. 

\paragraph{Decode timing.} We measure end-to-end decode speed by processing a fixed prompt to fill the model's key-value cache. We then capture one full decode step in a CUDA graph and replay it to generate 128 tokens per sequence. We report the median decode throughput over five timed generations, each with 128 graph replays, excluding prompt processing. 

We also time the last layer's MLP separately at the same batch size to see how much time the MLP itself takes. We capture the MLP forward pass in its own CUDA graph and report the median runtime over 50 replays. 

\paragraph{Accuracy.} Sparsifying the model can reduce model quality. We compare different ways of selecting weights to prune, including magnitude pruning, Wanda~\cite{sun2024simpleeffectivepruningapproach}, and random pruning. For score-based block pruning, we sum the scores of the weights in each block and prune blocks with the lowest scores. 

For our main recovery experiments on Qwen3-1.7B, we use Wanda as our pruning criterion. We compare block pruning with 2:4 and whole-neuron pruning at 50\% target sparsity in the pruned layers. We prune blocks and whole neurons gradually and apply the 2:4 mask in one step. We use FineWeb-Edu to run recovery training, with equal token budgets for Spartan and the baselines. We fine-tune each pruned model using knowledge distillation from the original dense model~\cite{hinton2015distillingknowledgeneuralnetwork}. The training loss combines the KL divergence between the teacher and the student's predicted token distributions with the next-token cross-entropy loss:

\begin{equation}
\mathcal{L} =
D_{\mathrm{KL}}(p_{\mathrm{teacher}} \| p_{\mathrm{student}})
+ 0.5\,\mathcal{L}_{\mathrm{CE}},
\end{equation}

where $p_{\mathrm{teacher}}$ and $p_{\mathrm{student}}$ are the predicted token distributions of the dense and pruned models, respectively, and $\mathcal{L}_{\mathrm{CE}}$ is the next-token cross-entropy loss. In the equal-budget comparison, we train each pruned model on approximately 8M tokens of FineWeb-Edu. We measure perplexity on 32 windows of 2048 tokens from the WikiText-2 test split and on 32 held-out FineWeb-Edu windows of the same length.

\paragraph{Significance testing.} For Qwen3-8B decode at batch size 1, we run dense six times and Spartan (block size 64) five times at each of 50\% and 80\% sparsity. We compare throughput using an exact two-sided Mann--Whitney \textit{U} test~\cite{10.1214/aoms/1177730491}. Each run starts in a fresh process with a fixed random seed. Spartan tunes its tiles in each process. The other speed comparisons, including reduced-width controls and kernel ablations, use one run per configuration. The timing repetitions within a run are separate from these independent runs.

\subsection{Experimental details}

We list the experimental configuration in Table~\ref{tab:setup}. Both Qwen3-1.7B and Qwen3-8B~\cite{yang2025qwen3technicalreport} are decoder-only transformers with grouped-query attention (GQA), RMSNorm and bias-free SwiGLU MLPs using a 3\x{} intermediate expansion. MLP weights make up 1.06B of 1.72B parameters (61\%) in Qwen3-1.7B and 5.44B of 8.19B parameters (66\%) in Qwen3-8B. For the main timing experiments, we randomly generate sparse layouts at the stated sparsity on all layers, with gate and up sharing a layout.

\begin{table}[htbp]
  \centering
  \small
  \begin{tabular}{lrrr}
    \toprule
    \multicolumn{4}{l}{\textbf{Models}} \\
    \midrule
    Model & Hidden & Intermediate & Layers \\
    Qwen3-1.7B & 2048 & 6144 & 28 \\
    Qwen3-8B   & 4096 & 12288 & 36 \\
    \midrule
    \multicolumn{4}{l}{\textbf{Hardware and software}} \\
    \midrule
    GPUs & \multicolumn{3}{l}{A100 80GB SXM4, H100 80GB SXM} \\
    PyTorch & \multicolumn{3}{l}{2.15.0 (CUDA 13.2 build)} \\
    Triton & \multicolumn{3}{l}{3.9.0} \\
    Precision & \multicolumn{3}{l}{bf16 weights and activations, fp32 accumulation} \\
    \midrule
    \multicolumn{4}{l}{\textbf{Benchmark settings}} \\
    \midrule
    Decode batch sizes & \multicolumn{3}{l}{1, 4, 16, 32, 64} \\
    Prompt length & \multicolumn{3}{l}{64 tokens per sequence} \\
    Generated length & \multicolumn{3}{l}{128 tokens per sequence} \\
    Decoding strategy & \multicolumn{3}{l}{Greedy} \\
    Prefill size & \multicolumn{3}{l}{$M = 8192$ token rows} \\
    Block sizes & \multicolumn{3}{l}{64, 128} \\
    Block-size study & \multicolumn{3}{l}{16, 32, 64, 128} \\
    Sparsity & \multicolumn{3}{l}{50\%, 80\%} \\
    Single-product study & \multicolumn{3}{l}{50\%, 65\%, 80\%, 90\%} \\
    \bottomrule
  \end{tabular}
  \caption{Configuration of the speed experiments.}
  \label{tab:setup}
\end{table}

\subsection{Results}

\subsubsection{Decode}

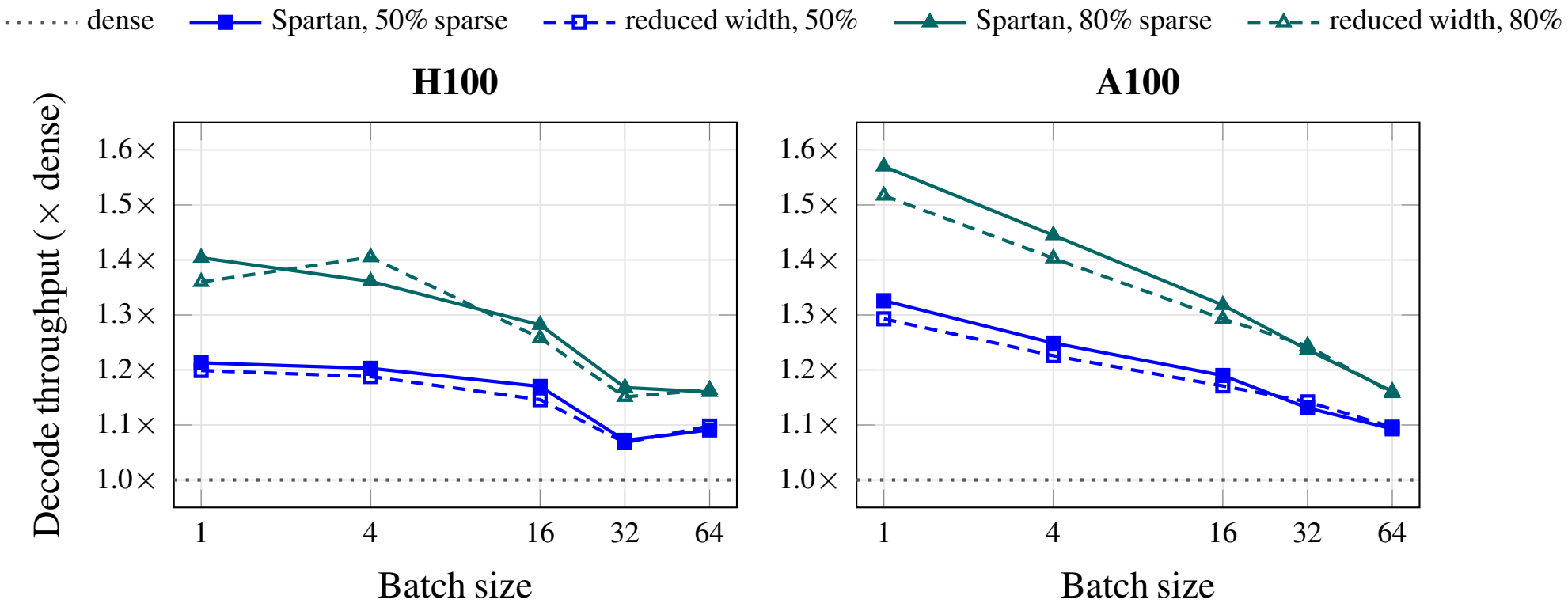
\begin{figure}[htbp]
  \centering
  \begin{tikzpicture}
    \begin{axis}[
        name=h100plot,
        width=0.45\linewidth, height=4.8cm,
        title={H100},
        title style={font=\small\bfseries, yshift=-3pt},
        xlabel={Batch size},
        ylabel={Decode throughput (\(\times\) dense)},
        xmode=log, log basis x=2,
        xmin=0.8, xmax=80, ymin=0.95, ymax=1.65,
        xtick={1,4,16,32,64},
        xticklabels={1,4,16,32,64},
        ytick={1.0,1.1,1.2,1.3,1.4,1.5,1.6},
        yticklabels={1.0\(\times\),1.1\(\times\),1.2\(\times\),
                     1.3\(\times\),1.4\(\times\),1.5\(\times\),
                     1.6\(\times\)},
        label style={font=\small},
        tick label style={font=\scriptsize},
        grid=major, grid style={black!10},
        legend columns=5,
        legend style={
          font=\scriptsize,
          at={(1.09,1.18)}, anchor=south,
          draw=none, fill=none,
          /tikz/every even column/.append style={column sep=6pt}
        },
        legend cell align=left]

      \addplot[black!65, dotted, thick, domain=0.8:80] {1.0};

      \addplot[blue, thick, mark=square*, mark size=1.4pt]
        coordinates {(1,1.213) (4,1.203) (16,1.170)
                     (32,1.072) (64,1.091)};

      \addplot[blue, thick, densely dashed, mark=square,
               mark options={solid}, mark size=1.4pt]
        coordinates {(1,1.199) (4,1.188) (16,1.146)
                     (32,1.068) (64,1.098)};

      \addplot[teal!80!black, thick, mark=triangle*,
               mark size=1.6pt]
        coordinates {(1,1.404) (4,1.361) (16,1.282)
                     (32,1.168) (64,1.160)};

      \addplot[teal!80!black, thick, densely dashed, mark=triangle,
               mark options={solid}, mark size=1.6pt]
        coordinates {(1,1.360) (4,1.405) (16,1.258)
                     (32,1.151) (64,1.164)};

      \legend{
        dense,
        {Spartan, 50\% sparse},
        {reduced width, 50\%},
        {Spartan, 80\% sparse},
        {reduced width, 80\%}
      }
    \end{axis}

    \begin{axis}[
        at={(h100plot.east)}, anchor=west, xshift=1.0cm,
        width=0.45\linewidth, height=4.8cm,
        title={A100},
        title style={font=\small\bfseries, yshift=-3pt},
        xlabel={Batch size},
        xmode=log, log basis x=2,
        xmin=0.8, xmax=80, ymin=0.95, ymax=1.65,
        xtick={1,4,16,32,64},
        xticklabels={1,4,16,32,64},
        ytick={1.0,1.1,1.2,1.3,1.4,1.5,1.6},
        yticklabels={1.0\(\times\),1.1\(\times\),1.2\(\times\),
                     1.3\(\times\),1.4\(\times\),1.5\(\times\),
                     1.6\(\times\)},
        label style={font=\small},
        tick label style={font=\scriptsize},
        grid=major, grid style={black!10}]

      \addplot[black!65, dotted, thick, domain=0.8:80] {1.0};

      \addplot[blue, thick, mark=square*, mark size=1.4pt]
        coordinates {(1,1.326) (4,1.249) (16,1.190)
                     (32,1.131) (64,1.093)};

      \addplot[blue, thick, densely dashed, mark=square,
               mark options={solid}, mark size=1.4pt]
        coordinates {(1,1.293) (4,1.226) (16,1.171)
                     (32,1.142) (64,1.096)};

      \addplot[teal!80!black, thick, mark=triangle*,
               mark size=1.6pt]
        coordinates {(1,1.570) (4,1.445) (16,1.318)
                     (32,1.237) (64,1.161)};

      \addplot[teal!80!black, thick, densely dashed, mark=triangle,
               mark options={solid}, mark size=1.6pt]
        coordinates {(1,1.517) (4,1.403) (16,1.293)
                     (32,1.244) (64,1.158)};
    \end{axis}
  \end{tikzpicture}

  \caption{Qwen3-8B decode throughput relative to the full-width dense baseline on H100 and A100. Solid lines show Spartan's block-sparse MLPs with block size 64. Dashed lines show dense MLPs of reduced width. Each point above batch size 1 comes from a single run.}
  \label{fig:decode}
\end{figure}

Figure~\ref{fig:decode} and Table~\ref{tab:decode} show Qwen3-8B decode throughput. At batch size 1, throughput improves by 21\% and 40\% on the H100 at 50\% and 80\% sparsity, respectively. On the A100, it improves by 33\% and 57\%. Peak memory on the H100 falls from 16.5\,GB to 11.1\,GB at 50\% sparsity and 7.8\,GB at 80\%.  In each of the four batch-1 comparisons, every Spartan run exceeds the throughput of every full-width dense run (exact two-sided Mann--Whitney $U$ test, $p=0.0043$ for each comparison).

The throughput gains generally shrink as batch size increases. With more sequences in the batch, the model reuses each weight across more token rows. Reading the weights then accounts for a smaller share of the total cost.

The reduced-width MLPs retain approximately the same number of weights as Spartan. Their decode throughput is close to Spartan's at each batch size (Table~\ref{tab:decode}). We ran each reduced-width setting once, so the small differences provide limited evidence of a speed advantage for either method.

\begin{table}[htbp]
  \centering
  \footnotesize
  \setlength{\tabcolsep}{4pt}
  \begin{tabular}{lrrrrrr}
    \toprule
    & \multicolumn{5}{c}{Decode throughput (tokens/s)} & Memory (GB) \\
    \cmidrule(lr){2-6}
    MLP & B=1 & B=4 & B=16 & B=32 & B=64 & B=1 \\
    \midrule
    \multicolumn{7}{l}{\textbf{H100}} \\
    Dense                & 98.7  & 361 & 1145 & 1993 & 2864 & 16.5 \\
    Spartan, 50\% sparse & 119.8 & 435 & 1340 & 2137 & 3124 & 11.1 \\
    Reduced width, 50\%  & 118.4 & 429 & 1312 & 2129 & 3145 & 11.0 \\
    Spartan, 80\% sparse & 138.6 & 491 & 1468 & 2327 & 3320 & 7.8 \\
    Reduced width, 80\%  & 134.3 & 507 & 1440 & 2293 & 3332 & 7.8 \\
    \midrule
    \multicolumn{7}{l}{\textbf{A100}} \\
    Dense                & 65.7  & 242 & 750 & 1182 & 1685 & 16.4 \\
    Spartan, 50\% sparse & 87.1  & 302 & 892 & 1337 & 1840 & 11.0 \\
    Reduced width, 50\%  & 84.9  & 296 & 878 & 1350 & 1847 & 11.0 \\
    Spartan, 80\% sparse & 103.1 & 349 & 988 & 1462 & 1956 & 7.8 \\
    Reduced width, 80\%  & 99.6  & 339 & 969 & 1470 & 1950 & 7.7 \\
    \bottomrule
  \end{tabular}

  \caption{Qwen3-8B decode throughput at various batch sizes and peak GPU memory at batch size 1. Spartan uses block-sparse MLPs with block size 64. Reduced-width MLPs retain approximately the same number of weights as Spartan at each sparsity level.}
  \label{tab:decode}
\end{table}

The gains are smaller for Qwen3-1.7B. At batch size 1, throughput improves by 11.5\% and 17.0\% on the H100 at 50\% and 80\% sparsity, respectively. On the A100, it improves by 16.5\% and 23.6\% (Table~\ref{tab:decode1p7b} in Appendix~\ref{app:sweeps}). In this smaller model, launch overhead can account for a larger share of decode time.

\subsubsection{MLP runtime and prefill products}

Table~\ref{tab:forward} compares the last layer's MLP during decode with the individual MLP products during prefill. Runtimes are relative to the full-width dense baseline. 

During decode, Spartan's MLP time relative to dense is close to the fraction of weights kept. At batch size 1 with block size 64, it takes about half the dense time at 50\% sparsity and roughly a third or less at 80\%. The reduced-width MLP has similar runtimes.

During prefill, block size matters more on the H100. At 50\% sparsity, for example, the average relative runtime for Qwen3-8B falls from 0.92 with block size 64 to 0.67 with block size 128. The reduced-width MLP is faster than either block size in every prefill setting shown. We time a representative gate/up projection and the down projection separately. We do not measure the total time the model takes to process the prompt.

On the Qwen3-1.7B prefill products, dense Triton takes 1.01--1.08 times the corresponding cuBLAS runtime across the two GPUs. This comparison helps separate the cost of using Triton from the additional work of sparse indexing and gathering.

\begin{table}[htbp]
  \centering
  \footnotesize
  \setlength{\tabcolsep}{4pt}
  \begin{tabular}{llrrrrrr}
    \toprule
    & & \multicolumn{3}{c}{50\% sparsity} & \multicolumn{3}{c}{80\% sparsity} \\
    \cmidrule(lr){3-5}\cmidrule(lr){6-8}
    GPU & Model / batch & $b=64$ & $b=128$ & Reduced & $b=64$ & $b=128$ & Reduced \\
    \midrule
    \multicolumn{8}{l}{\textbf{Decode}} \\
    A100 & 8B / 1   & 0.51 & 0.54 & 0.53 & 0.26 & 0.26 & 0.28 \\
    A100 & 8B / 16  & 0.48 & 0.53 & 0.55 & 0.26 & 0.26 & 0.30 \\
    H100 & 8B / 1   & 0.56 & 0.59 & 0.61 & 0.30 & 0.31 & 0.36 \\
    H100 & 8B / 16  & 0.54 & 0.58 & 0.60 & 0.29 & 0.31 & 0.37 \\
    \midrule
    \multicolumn{8}{l}{\textbf{Prefill} ($M=8192$)} \\
    A100 & 1.7B & 0.60 & 0.57 & 0.53 & 0.29 & 0.27 & 0.22 \\
    A100 & 8B   & 0.61 & 0.55 & 0.51 & 0.27 & 0.24 & 0.21 \\
    H100 & 1.7B & 0.87 & 0.72 & 0.51 & 0.46 & 0.39 & 0.22 \\
    H100 & 8B   & 0.92 & 0.67 & 0.52 & 0.42 & 0.32 & 0.22 \\
    \bottomrule
  \end{tabular}
  \caption{Runtime relative to the full-width dense baseline. For decode, we time the last layer's MLP and divide its median time by the corresponding dense median. For prefill, we time the gate/up and down projections separately at $M=8192$. We report the mean of the three projection-relative runtimes, counting the shared gate/up measurement twice. Reduced denotes the dense MLP with the same weight budget.}
  \label{tab:forward}
\end{table}

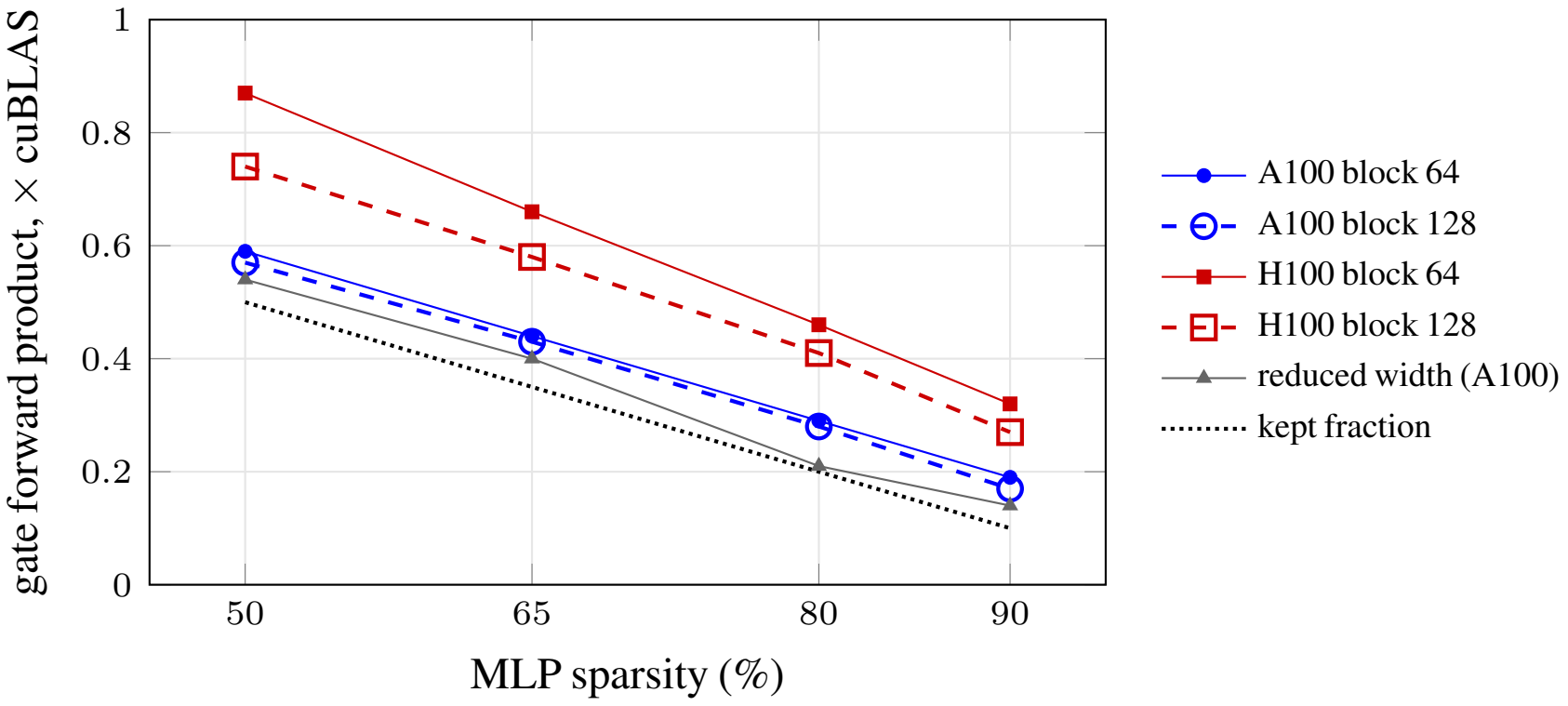
\begin{figure}[htbp]
  \centering
  \begin{tikzpicture}
    \begin{axis}[
        width=0.6\linewidth, height=5.6cm,
        xlabel={MLP sparsity (\%)}, ylabel={gate forward product, \x{} cuBLAS},
        xmin=45, xmax=95, ymin=0, ymax=1.0, xtick={50,65,80,90},
        legend style={font=\scriptsize, at={(1.04,0.5)}, anchor=west, draw=none,
        fill=none}, legend cell align=left, label style={font=\small},
        tick label style={font=\scriptsize}, grid=major, grid style={black!10}]
      \addplot[blue, mark=*, mark size=1.3pt] coordinates {(50,0.59) (65,0.44) (80,0.29) (90,0.19)};
      \addplot[blue, dashed, thick, mark=o, mark size=2.4pt, mark options={solid,fill=white,line width=0.8pt}] coordinates {(50,0.57) (65,0.43) (80,0.28) (90,0.17)};
      \addplot[red!80!black, mark=square*, mark size=1.3pt] coordinates {(50,0.87) (65,0.66) (80,0.46) (90,0.32)};
      \addplot[red!80!black, dashed, thick, mark=square, mark size=2.4pt, mark options={solid,fill=white,line width=0.8pt}] coordinates {(50,0.74) (65,0.58) (80,0.41) (90,0.27)};
      \addplot[black!60, mark=triangle*, mark size=1.5pt] coordinates {(50,0.54) (65,0.40) (80,0.21) (90,0.14)};
      \addplot[black, densely dotted, thick] coordinates {(50,0.5) (65,0.35) (80,0.2) (90,0.1)};
      \legend{A100 block 64, A100 block 128, H100 block 64, H100 block 128, reduced width (A100), kept fraction}
    \end{axis}
  \end{tikzpicture}
  \caption{Cost of the gate forward product of Qwen3-1.7B at $M = 8192$ against
  sparsity. The dotted line is the fraction of blocks kept. One run per point.}
  \label{fig:sparsity}
\end{figure}

\subsubsection{Comparison with 2:4 sparsity}

Table~\ref{tab:twofour} compares Spartan with NVIDIA's 2:4 implementation at 50\% sparsity. For each product, we test the available cuSPARSELt algorithms and report the fastest measured runtime. 

On the tested batch-1 decode projections, Spartan is faster than 2:4 on both GPUs. At batch size 1 for Qwen3-8B, the 2:4 products take 0.79 times cuBLAS time on the A100 and 1.26 times on the H100. With block size 64, Spartan takes about 0.57 times cuBLAS time on both GPUs.

During prefill, the comparison depends on the GPU and block size. For Qwen3-1.7B on the A100, 2:4 and Spartan have similar runtimes. On the H100, 2:4 takes 0.70 times cuBLAS time, close to Spartan with block size 128 (0.72) and faster than Spartan with block size 64 (0.87).

\begin{table}[htbp]
  \centering
  \footnotesize
  \setlength{\tabcolsep}{4pt}
  \begin{tabular}{llrrr}
    \toprule
    & & & \multicolumn{2}{c}{Spartan} \\
    \cmidrule(lr){4-5}
    GPU & Workload & NVIDIA 2:4 & $b=64$ & $b=128$ \\
    \midrule
    \multicolumn{5}{l}{\textbf{Decode}} \\
    A100 & 8B, batch 1 & 0.79 & 0.56 & 0.57 \\
    H100 & 8B, batch 1 & 1.26 & 0.58 & 0.58 \\
    \midrule
    \multicolumn{5}{l}{\textbf{Prefill} ($M=8192$)} \\
    A100 & 1.7B & 0.60 & 0.60 & 0.57 \\
    H100 & 1.7B & 0.70 & 0.87 & 0.72 \\
    \bottomrule
  \end{tabular}
  \caption{Runtime relative to cuBLAS at 50\% sparsity. As in Table~\ref{tab:forward}, we report the mean of the three projection-relative runtimes, counting the representative gate/up measurement twice. The 2:4 results use the fastest measured cuSPARSELt algorithm per product.}
  \label{tab:twofour}
\end{table}

\subsubsection{Effect of block size}

Table~\ref{tab:sweep8b} shows how block size affects the gate projection. During decode at batch size 1, block sizes 64 and 128 have similar runtimes on both GPUs.

During prefill, larger blocks help most on the H100. At 50\% sparsity, block size 64 takes 0.84 times cuBLAS time and block size 128 takes 0.73 times. Block size 16 takes 4.08 times cuBLAS time. On the A100, the gap between block sizes 64 and 128 is smaller.
\begin{table}[htbp]
  \centering
  \small
  \begin{tabular}{llcccc}
    \toprule
    & & \multicolumn{4}{c}{Block size} \\
    \cmidrule(lr){3-6}
    GPU & Sparsity & 16 & 32 & 64 & 128 \\
    \midrule
    \multicolumn{6}{l}{\textbf{Decode} \quad Qwen3-8B, $M=1$} \\
    A100 & 50\% & 0.59 & 0.55 & 0.54 & 0.56 \\
    A100 & 80\% & 0.30 & 0.27 & 0.27 & 0.27 \\
    H100 & 50\% & 0.65 & 0.57 & 0.58 & 0.57 \\
    H100 & 80\% & 0.32 & 0.29 & 0.30 & 0.31 \\
    \midrule
    \multicolumn{6}{l}{\textbf{Prefill} \quad Qwen3-1.7B, $M=8192$} \\
    A100 & 50\% & 1.96 & 0.85 & 0.59 & 0.57 \\
    A100 & 80\% & 1.00 & 0.38 & 0.29 & 0.27 \\
    H100 & 50\% & 4.08 & 1.47 & 0.84 & 0.73 \\
    H100 & 80\% & 2.10 & 0.68 & 0.45 & 0.41 \\
    \bottomrule
  \end{tabular}
  \caption{Gate projection runtime relative to cuBLAS at each block size. We time each product with the paired timer.
  Measurements from this separate sweep at block sizes 64 and 128 differ from those in
  Figure~\ref{fig:sparsity} and Table~\ref{tab:perproduct} by
  up to 0.03 (for example, 0.84 vs.\ 0.87 and 0.73 vs.\ 0.74 on
  the H100 50\% prefill gate).}
  \label{tab:sweep8b}
\end{table}

\subsubsection{Kernel ablation}

Table~\ref{tab:ablation} shows how the last layer's MLP runtime changes as we add each kernel optimization. Among the optimizations added to the base kernel, the largest drop in MLP time comes from prefetching the next step's indices. On the A100, MLP time falls from 0.154 to 0.117\,ms. On the H100, it falls from 0.086 to 0.075\,ms. Fusing gate and up reduces the time further on both GPUs. In decode, fusion reduces the combined time for gate, up and activation by 15--17\% at 50\% sparsity and 21--28\% at 80\%.

In the single-run ablation at 50\% sparsity and block size 64, adding the weight eviction hint reduces H100 MLP time by 3.7\% at batch size 1 and 6.6\% at batch size 16. On the A100, the change is less than 1\% in either direction.

\begin{table}[htbp]
  \centering
  \footnotesize
  \begin{tabular}{lrr}
    \toprule
    Configuration & A100 (ms) & H100 (ms) \\
    \midrule
    Dense                  & 0.204 & 0.117 \\
    Spartan, base          & 0.154 & 0.086 \\
    + Index prefetch       & 0.117 & 0.075 \\
    + Fused gate and up    & 0.105 & 0.066 \\
    + Weight eviction hint & 0.105 & 0.064 \\
    \bottomrule
  \end{tabular}
  \caption{Last-layer MLP runtime for Qwen3-8B decode at batch size 1, 50\% sparsity and block size 64. Each Spartan row adds the indicated feature to the preceding Spartan configuration. Each row is one run. The A100 machine differs from the one in Table~\ref{tab:decode}.}
  \label{tab:ablation}
\end{table}

\begin{table}[htbp]
  \centering
  \footnotesize
  \begin{tabular}{lll}
    \toprule
    Component & Measurement & Runtime reduction \\
    \midrule
    Index prefetch & Decode MLP call & 24\% A100, 13\% H100 \\
    Index prefetch & Prefill products & 14--17\% A100 \\
      & & 16--17\% H100, block 64 \\
      & & 30--37\% H100, block 128 \\
    Gate/up fusion & Decode gate, up, activation & 15--17\% at 50\% sparsity \\
      & & 21--28\% at 80\% sparsity \\
    Weight eviction hint & Decode MLP call & 3.7--6.6\% H100, negligible on A100 \\
    \bottomrule
  \end{tabular}
  \caption{Runtime reduction when enabling each component. MLP-call
  values use unrounded times from the ablation in Table~\ref{tab:ablation} and include batch size 16 for the eviction hint. Other values use paired
  timing of individual operations.}
  \label{tab:components}
\end{table}

\subsubsection{Accuracy after pruning and recovery}
\label{sec:accuracy}

Table~\ref{tab:accuracy} compares the pruning approaches after running recovery training with the same 8M-token budget. On WikiText-2, block pruning reaches a perplexity of 27.50. Whole-neuron pruning reaches 21.55 and 2:4 sparsity reaches 17.26.

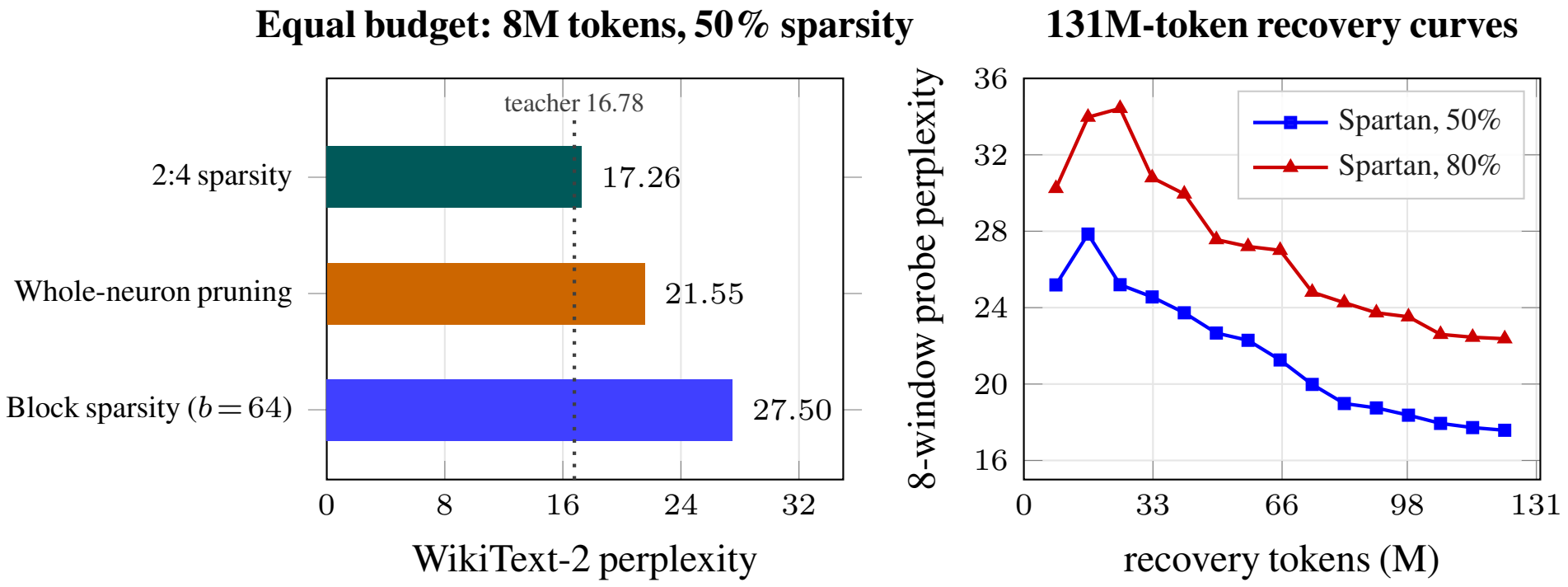
\begin{figure}[htbp]
  \centering
  \begin{tikzpicture}
    \begin{axis}[
        name=accpanel,
        xbar,
        bar width=14pt,
        width=0.41\linewidth, height=4.8cm,
        title={Equal budget: 8M tokens, 50\% sparsity},
        title style={font=\small\bfseries, yshift=-2pt},
        xlabel={WikiText-2 perplexity},
        xmin=0, xmax=35,
        ymin=0.4, ymax=3.85,
        xtick={0,8,16,24,32},
        ytick={1,2,3},
        yticklabels={
          {Block sparsity ($b=64$)},
          {Whole-neuron pruning},
          {2:4 sparsity}
        },
        label style={font=\small},
        tick label style={font=\scriptsize},
        xmajorgrids=true, grid style={black!10},
        nodes near coords,
        nodes near coords align={horizontal},
        every node near coord/.append style={
          font=\scriptsize, black, xshift=1pt,
          /pgf/number format/fixed, /pgf/number format/fixed zerofill, /pgf/number format/precision=2
        }]
      \addplot[fill=teal!70!black, draw=none, bar shift=0pt] coordinates {(17.26,3)};
      \addplot[fill=orange!80!black, draw=none, bar shift=0pt] coordinates {(21.55,2)};
      \addplot[fill=blue!75, draw=none, bar shift=0pt] coordinates {(27.50,1)};
      \draw[black!75, dotted, thick] (axis cs:16.78,0.4) -- (axis cs:16.78,3.55);
      \node[anchor=south, font=\tiny, black!75, inner sep=1pt] at (axis cs:16.78,3.52) {teacher 16.78};
    \end{axis}
    \begin{axis}[
        at={(accpanel.east)}, anchor=west, xshift=1.45cm,
        width=0.41\linewidth, height=4.8cm,
        title={131M-token recovery curves},
        title style={font=\small\bfseries, yshift=-2pt},
        xlabel={recovery tokens (M)}, ylabel={8-window probe perplexity},
        xmin=0, xmax=132, ymin=15, ymax=36,
        xtick={0,33,66,98,131},
        ytick={16,20,24,28,32,36},
        label style={font=\small},
        tick label style={font=\scriptsize},
        grid=major, grid style={black!10},
        legend style={font=\scriptsize, at={(0.97,0.97)}, anchor=north east, draw=black!20, fill=white, fill opacity=0.9},
        legend cell align=left]
      \addplot[blue, thick, mark=square*, mark size=1.1pt] coordinates {
        (8.2,25.19) (16.4,27.85) (24.6,25.20) (32.8,24.56) (41.0,23.73)
        (49.2,22.67) (57.3,22.29) (65.5,21.26) (73.7,19.98) (81.9,18.98)
        (90.1,18.75) (98.3,18.37) (106.5,17.94) (114.7,17.72) (122.9,17.58)
      };
      \addplot[red!80!black, thick, mark=triangle*, mark size=1.3pt] coordinates {
        (8.2,30.24) (16.4,33.97) (24.6,34.43) (32.8,30.80) (41.0,29.95)
        (49.2,27.56) (57.3,27.20) (65.5,27.00) (73.7,24.81) (81.9,24.26)
        (90.1,23.73) (98.3,23.52) (106.5,22.60) (114.7,22.45) (122.9,22.37)
      };
      \legend{{Spartan, 50\%}, {Spartan, 80\%}}
    \end{axis}
  \end{tikzpicture}
  \caption{Recovery perplexity for Qwen3-1.7B. Left: 32-window WikiText-2 test perplexity at
  equal sparsity (50\%) and equal recovery budget (8M tokens) from
  Table~\ref{tab:accuracy} (dotted line: dense teacher at 16.78). Right: intermediate
  perplexity during the 131M-token block-64 runs, scored every 1000 steps (8.2M tokens)
  on an 8-window WikiText-2 probe.}
  \label{fig:accuracy}
\end{figure}

With a longer recovery run, the block-sparse model improves. At 50\% sparsity, perplexity falls to 18.98 after 131M tokens. Figure~\ref{fig:accuracy} shows the recovery curves on a smaller evaluation probe. We did not perform a longer recovery run for the 2:4 and whole-neuron controls.

\begin{table}[htbp]
  \centering
  \begin{tabular}{lccc}
    \toprule
    Model (Qwen3-1.7B unless noted) & Recovery tokens & WikiText-2 & Held-out FineWeb-Edu \\
    \midrule
    Dense (the teacher) & 0 & 16.78 & 16.34 \\
    Dense Qwen3-0.6B, distilled & 33M & 18.57 & 18.35 \\
    \midrule
    2:4 weight pruning, 50\% & 8M & 17.26 & 16.17 \\
    Whole neurons removed, 50\% & 8M & 21.55 & 19.44 \\
    $64\times64$ block pruning, 50\% & 8M & 27.50 & 23.72 \\
    \midrule
    $64\times64$ block pruning, 50\% & 131M & 18.98 & 16.58 \\
    $64\times64$ block pruning, 80\% & 131M & 23.85 & 19.33 \\
    \bottomrule
  \end{tabular}
  \caption{Perplexity after recovery. We rank blocks by the sum of their Wanda scores and keep the highest-scoring blocks in each matrix (Appendix~\ref{app:accuracy}). We do not prune weights in the first three transformer layers. Pruning an average of 50\% of the MLP weights in the remaining layers removes 0.47B of the model's 1.72B parameters. At 80\%, it removes 0.76B. We report one run per row, except for block pruning with 8M recovery tokens. That row averages three seeds, with standard deviations of 0.55 on WikiText-2 and 0.02 on FineWeb-Edu.}
  \label{tab:accuracy}
\end{table}

On the H100, applying the recovered Qwen3-1.7B mask to the original weights improves decode throughput by 9.3\% at batch size 1, compared with 11.5\% for the uniformly sparse model at 50\% sparsity. At batch size 16, the corresponding gains are 6.4\% and 8.0\%. Each measurement uses a single run. The recovered mask keeps the first three layers dense and retains 55.4\% of all MLP weights.
\section{Analysis}

\label{sec:analysis}

\paragraph{Decode.} During batch-1 decode, each MLP projection processes one token. Spartan reads only the kept weight blocks, so it transfers fewer weight bytes from HBM than the full-width dense baseline. On the H100, the last layer's Qwen3-8B MLP takes about 0.065\,ms with Spartan at 50\% sparsity and 0.035\,ms at 80\%, compared with 0.116\,ms for the full-width dense MLP. The corresponding runtime ratios are 0.56 and 0.30 (Table~\ref{tab:forward}).

A reduced-width MLP achieves a similar saving by removing whole neurons (Table~\ref{tab:forward}). This suggests that much of Spartan's gain over the full-width dense MLP comes from reading fewer weights.

The fractional reduction in runtime is smaller than the fraction of weight bytes removed. To compute its output, Spartan reads the block indices, gathers the matching columns of the input, multiplies the input and weight tiles, and accumulates the partial sums before writing the result to memory. These operations take time even when fewer weights are kept.

As the batch size grows, both Spartan and the dense MLP reuse each loaded weight across more token rows. As they perform more arithmetic for each byte read, they move toward the compute-bound regime, where Spartan's IO-awareness is less effective. As a consequence, on the H100 at 50\% sparsity, Spartan's throughput gain over the dense model falls from 21\% at batch size 1 to 9\% at batch size 64 (Table~\ref{tab:decode}).

\paragraph{Prefill.} At $M=8192$, the dense product reuses weights across many token rows and exceeds the HBM balance point on both GPUs. Spartan skips the arithmetic for removed blocks. Each program still needs to load its input and weight tiles, however, and the rate of these reads can limit how quickly it performs the arithmetic.

Weight pruning leaves the activation dimensions unchanged. For the Qwen3-1.7B gate projection, $X$ occupies 34\,MB and $Y$ occupies 101\,MB, compared with 25\,MB for dense $W$. Other output tiles may still need columns of $X$ that one program skips, and the kernel writes all of $Y$.

On the A100 with block size 64, this projection takes 0.59, 0.44, 0.29 and 0.19 times the dense runtime at 50\%, 65\%, 80\% and 90\% sparsity, respectively (Figure~\ref{fig:sparsity}). Each ratio exceeds the fraction of weights retained by about 0.09. This nearly constant difference is consistent with fixed costs such as activation traffic and output processing, although the timings do not isolate their contributions.

As Equation~\ref{eq:tile-intensity} shows, a smaller $b$ limits how much arithmetic the program can perform per byte read from L2. Increasing $T_M$ allows more reuse of the weights, but the register limit described in Section~\ref{ref:approach} also limits the tile size.

The following is an explanation of why block size matters more on the H100: As described in Appendix~\ref{app:roofline}, Spartan's prefill
performance can be limited by L2 bandwidth. The effective L2 balance
point, based on cuBLAS throughput and sustained L2 bandwidth, is
49 FLOP/byte for the A100 and 79 FLOP/byte for the H100. At a block size of 64, Spartan's selected tiles reach 51.2 FLOP/byte on the A100 and 56.9 FLOP/byte on the H100. The A100 tile is above its L2 balance point, while the H100 tile is below it. With block size 128, Spartan can reach 85.3 FLOP/byte. This helps explain why increasing the block size improves Spartan's prefill runtime more on the H100 (Table~\ref{tab:forward}).

The reduced-width dense MLP is still faster than Spartan in all the prefill settings shown in Table~\ref{tab:forward}. It performs a smaller dense product and does not need to look up or gather individual weight blocks.

\section{Conclusion}

\paragraph{Highlights.} We started our investigation with the question of whether applying
IO-awareness to block-sparse MLP layers could realize the efficiency
potential of sparsity during inference. Our results show that IO-awareness
and kernel optimizations for block-sparse matrix multiplication can
improve decode throughput and reduce peak memory use relative to a
full-width dense baseline, particularly at small batch sizes.

We also find that block sparsity can improve efficiency during the
compute-bound prefill stage. The size of the improvement depends on
the model, the GPU and the sparsity block size. A reduced-width dense
MLP with the same weight budget achieves similar decode throughput
to Spartan and runs faster on the tested prefill products.

Block pruning, however, comes at a cost to model accuracy. In our
experiments, block pruning yields higher perplexity than 2:4 sparsity
and whole-neuron pruning after the same recovery training budget.
Longer recovery training substantially improves the perplexity of
the block-sparse model, though we have yet to establish how it
compares with the other pruning methods at that budget.

Our results show that block sparsity can translate into faster
inference. Whether it offers an advantage over reducing the MLP
width at the same weight budget remains an open question.

\paragraph{Limitations.} We evaluate only the forward pass, so we do not know how much block sparsity could speed up training. We measure accuracy on Qwen3-1.7B, so the accuracy of Qwen3-8B at the reported sparsities remains unknown. We repeat the main batch-1 decode comparisons, but more runs would allow us to apply the rigor of statistical testing to the differences between methods across more settings.

We measure model quality using perplexity but we do not evaluate downstream task performance. We also do not compare Spartan with weight quantization or test whether the two approaches work well together. We have not compared Spartan to or evaluated its synergies with the mixture-of-experts (MoE) approach.

\paragraph{Future research.} A question we leave for future research is: When does block sparsity preserve more accuracy than a reduced-width MLP at the same weight budget? Higher sparsity and longer, matched recovery runs could provide an answer.

We limited our exploration to block sparsity with square blocks, but rectangular blocks could allow finer pruning. For example, $8\times64$ blocks would span eight input features and 64 output features in our $K\times N$ convention. We have not tested their accuracy or speed.

Other directions include testing taller blocks for prefill and evaluating the sparse backward pass for recovery training. Quantizing the retained weight blocks could further reduce memory traffic, though the cost of dequantization may offset some of the savings.

\section{AI use disclosure}
We used generative AI tools to assist with literature review, research ideation and prototyping, experimental implementation and analysis, generation of tables and figures, and manuscript refinement. All AI-generated content was thoroughly reviewed for correctness and clarity. We take full responsibility for this work.

\bibliographystyle{unsrt}
\bibliography{references}

\appendix

\section{Accuracy track}
\label{app:accuracy}

\paragraph{Protocol.} Our main block-pruning experiments use Qwen3-1.7B with $64 \times 64$ blocks and a shared layout across the gate and up projections. We score blocks and run recovery training on FineWeb-Edu, then measure perplexity on 32 windows of 2048 tokens from the WikiText-2 test split and 32 held-out FineWeb-Edu windows. Both the calibration corpus and the number of evaluation windows affect perplexity. The same one-shot 50\% model scores 97.6 on WikiText-2 when calibrated on WikiText-2 training text, but jumps to 246.8 when calibrated out of domain on FineWeb-Edu. With WikiText-2 calibration, evaluating on 8 windows instead of 32 gives 77.2 rather than 97.6 (Table~\ref{tab:oneshot}).

\paragraph{Block selection.} To rank $b \times b$ blocks, we sum an elementwise importance score over each block's entries. We test three criteria: Wanda ($|w_{ij}|\,\|x_j\|_2$, using input-feature $\ell_2$ norms measured on calibration batches and used by default in Table~\ref{tab:accuracy}), weight magnitude ($|w_{ij}|$), and first-order gradient saliency ($|g_{ij} w_{ij}|$). For a given projection, we keep the highest-scoring $\mathrm{round}((1 - s) \cdot N_\text{blocks})$ blocks globally across the matrix rather than fixing the count per block row. To share one layout between the gate and up projections, we normalize each matrix's block scores by its mean, sum the two normalized score grids, and take the top-$k$ blocks. The down projection selects its own top-$k$ blocks independently.

\paragraph{The one-shot collapse.} Table~\ref{tab:oneshot} shows that one-shot block masking substantially increases perplexity for both Wanda and magnitude pruning at block size 64. With Wanda, perplexity jumps 8\x{} from block size 1 to 2 (20.4 to 172), nearly 60\x{} from 2 to 4 ($9.9 \times 10^3$), and 35\x{} from 4 to 8 ($3.5 \times 10^5$). Pruning one layer at a time revealed two separate issues. First, layers 0 and 2 generate the small set of massive activations carried in the residual stream~\cite{sun2024massiveactivationslargelanguage}, so pruning layer 0 alone at 50\% raises perplexity to 116. Second, small per-layer losses of 0.5 to 2 points compound super-additively across depth. Simply keeping the early layers dense without refitting does not fix the collapse, leaving perplexity between $1.4 \times 10^4$ and $2.6 \times 10^4$ even with one, three, or six dense layers.

\begin{table}[htbp]
  \centering
  \small
  \begin{tabular}{lc}
    \toprule
    One-shot condition, 50\% (WikiText-2 calibration, 8 windows) & Perplexity \\
    \midrule
    Dense & 14.6 \\
    Wanda, block size 1 / 2 / 4 / 8 & 20.4 / 172 / $9.9 \times 10^3$ / $3.5 \times 10^5$ \\
    Wanda, block 64, masked only & $3.9 \times 10^5$ \\
    Magnitude, block 64, masked only & $9.9 \times 10^7$ \\
    Wanda, block 64, block-row refit & 3522 \\
    Wanda, block 64, sequential refit & 298 \\
    Wanda, block 64, first three layers dense, one-shot refit & 165 \\
    Wanda, block 64, first three layers dense, sequential refit & 77.2 \\
    \midrule
    Same refit, 32 windows, WikiText-2 / FineWeb-Edu calibration & 97.6 / 246.8 \\
    \bottomrule
  \end{tabular}
  \caption{One-shot block pruning of Qwen3-1.7B and the two repairs.}
  \label{tab:oneshot}
\end{table}

\paragraph{The refit.} For a fixed mask, we refit each output block's kept weights by least squares against the dense layer's calibration outputs, following the block-structured SparseGPT update~\cite{frantar2023sparsegptmassivelanguagemodels}. Layers are refit sequentially from layer 3 onward (leaving layers 0--2 dense), and under this protocol block sizes from 32 to 128 stay within 4--10\% of one another (and under one perplexity point after recovery).

\paragraph{The recovery recipe.} Recovery training combines output-distribution distillation from the dense teacher~\cite{hinton2015distillingknowledgeneuralnetwork} with half the standard next-token loss. We use a learning rate of $3 \times 10^{-4}$ on MLP weights and a third of that rate on attention and normalization layers. Sparsity ramps up on a cubic schedule~\cite{zhu2017prunepruneexploringefficacy} over the first part of training, with target sparsity decreasing linearly with depth (0.7 at layer 3 to 0.3 at layer 27 for 50\% mean sparsity, and 0.9 to 0.7 for 80\%). Each choice came from a screen of 1000-step runs summarized in Table~\ref{tab:screen}, where learning rate and per-layer budget had the largest effects. On an H100, each 131M-token run took about 2.5 hours.

\begin{table}[htbp]
  \centering
  \small
  \begin{tabular}{ll}
    \toprule
    Choice (50\%, block 64, 1000 steps, WikiText-2) & Effect \\
    \midrule
    Learning rate $2 \times 10^{-5}$ to $3 \times 10^{-4}$ & 46.4 to 33.4 \\
    Loss: distillation / next-token / both & 32.1 / 30.3 / 29.5 \\
    Gradual against one-shot pruning & 1.5 better \\
    Attention at a third of the MLP rate against the full rate & 3.8 better \\
    Criterion: magnitude / Wanda / random & 31.0 / 32.1 / 33.2 \\
    Sparsity falling with depth / rising, against uniform & 2.4 better / 2.1 worse \\
    Depth profile 0.7--0.3 / 0.8--0.2 / 0.9--0.1 (full recipe) & 27.50 / 27.20 / 26.72 \\
    Only layer 0 dense instead of layers 0--2 & 1.4 worse \\
    Block 64 against block 128 & 32.1 against 31.2 \\
    \bottomrule
  \end{tabular}
  \caption{Recovery experiments at 50\% target sparsity. Lower WikiText-2 perplexity is better.
  For the main 8M-token block-pruning result, the standard deviation was 0.55 across three
  seeds).}
  \label{tab:screen}
\end{table}

\section{Full sweeps}
\label{app:sweeps}

Table~\ref{tab:decode1p7b} gives the Qwen3-1.7B decode contrast across batches 1, 4 and 16. Table~\ref{tab:perproduct} gives the forward products at prefill shape one by one (under the paired timer).

\begin{table}[htbp]
  \centering
  \small
  \begin{tabular}{llccccc}
    \toprule
    GPU & MLP (block 64) & batch 1 & batch 4 & batch 16 & MLP call (\x{} dense) & peak memory \\
    \midrule
    H100 & blocks, 50\% & +11.5\% & +10.6\% & +8.0\% & 0.65 & 0.70 \\
    H100 & blocks, 80\% & +17.0\% & +15.6\% & +12.4\% & 0.47 & 0.52 \\
    \midrule
    A100 & blocks, 50\% & +16.5\% & +11.0\% & +8.7\% & 0.54 & 0.70 \\
    A100 & blocks, 80\% & +23.6\% & +16.9\% & +12.9\% & 0.32 & 0.52 \\
    \bottomrule
  \end{tabular}
  \caption{Qwen3-1.7B decode throughput over dense at the same batch (one decode step
  replayed 128 times per generation, one run per cell), with batch 1 captured MLP call and peak
  memory as fractions of dense. Dense batch 1 runs at 202.4\,tokens/s (0.044\,ms MLP call,
  3.52\,GB) on the H100 and 145.0\,tokens/s (0.071\,ms, 3.49\,GB) on the A100.}
  \label{tab:decode1p7b}
\end{table}

\begin{table}[htbp]
  \centering
  \small
  \begin{tabular}{lcccccc}
    \toprule
    & \multicolumn{3}{c}{gate/up forward} & \multicolumn{3}{c}{down forward} \\
    GPU, model, sparsity & block 64 & block 128 & reduced & block 64 & block 128 & reduced \\
    \midrule
    A100 1.7B 50\% & 0.59 & 0.57 & 0.54 & 0.62 & 0.56 & 0.52 \\
    A100 1.7B 80\% & 0.29 & 0.28 & 0.21 & 0.28 & 0.26 & 0.23 \\
    A100 8B 50\% & 0.59 & 0.55 & 0.52 & 0.66 & 0.54 & 0.51 \\
    A100 8B 80\% & 0.26 & 0.25 & 0.21 & 0.27 & 0.22 & 0.21 \\
    \midrule
    H100 1.7B 50\% & 0.87 & 0.74 & 0.50 & 0.89 & 0.68 & 0.52 \\
    H100 1.7B 80\% & 0.46 & 0.41 & 0.22 & 0.45 & 0.35 & 0.24 \\
    H100 8B 50\% & 0.90 & 0.68 & 0.53 & 0.98 & 0.65 & 0.51 \\
    H100 8B 80\% & 0.41 & 0.33 & 0.22 & 0.45 & 0.29 & 0.21 \\
    \bottomrule
  \end{tabular}
  \caption{Prefill projection runtimes as fractions of their respective cuBLAS times at $M=8192$, using the paired timer. The gate/up column uses one representative projection for the two equal-shaped products. Reduced is the dense product of the reduced-width MLP.}
  \label{tab:perproduct}
\end{table}

\section{Block-size L2 cache roofline}
\label{app:roofline}

\paragraph{L2 cache balance points.} Section~\ref{ref:cost} compares a product's global arithmetic intensity $I(M)$ against the GPU's HBM balance point. In compute-bound prefill ($I \approx 1300$ FLOP/byte), HBM is no longer the bottleneck, but each SM must still feed its tensor cores from the L2 cache. On an A100 SXM, theoretical L2 bandwidth is 7.2\,TB/s~\cite{nvidia2020a100} and sustained read bandwidth is roughly 4.5--5.0\,TB/s, giving a peak L2 balance point of 43--69\,FLOP/byte. On an H100 SXM, Hopper L2 microbenchmarks~\cite{luo2024benchmarkingdissectingnvidiahopper} put bandwidth at roughly 7.8--8.9\,TB/s, or 111--127\,FLOP/byte against 989\,TFLOP/s peak. Relative to cuBLAS's achieved throughput on the prefill gate shape ($M = 8192$, $K = 2048$, $N = 6144$: ${\sim}235$\,TFLOP/s on A100 and ${\sim}655$\,TFLOP/s on H100), the sustained midpoints ($4.8$ and $8.3$\,TB/s) give effective balance points of $B_{\mathrm{L2}}^{\mathrm{cuBLAS}} \approx 49$ and $79$\,FLOP/byte. At 50\% sparsity, the kernel retains half the arithmetic. We estimate runtime relative to dense as $0.5 \times \max(1, B_{\mathrm{L2}}^{\mathrm{cuBLAS}} / I_{\mathrm{tile}})$ (Table~\ref{tab:roofline}). This estimate omits indexing and output stores and depends on the assumed bandwidth.

\paragraph{Why $T_N = b$ is the best case.} Per step of the reduction loop, a program computing a $T_M \times T_N$ output tile loads a $T_M \times T_K$ tile of $X$ ($2\,T_M T_K$ bytes) and a $T_K \times T_N$ tile of $W$ ($2\,T_K T_N$ bytes) from L2 cache---$2\,T_K(T_M + T_N)$ bytes in 16-bit---to perform $2\,T_M T_N T_K$ FLOPs, giving
\[
  I_{\mathrm{tile}}(T_M, T_N) \;=\; \frac{T_M T_N}{T_M + T_N}
  \;=\; \frac{T_N}{1 + T_N / T_M} \;<\; T_N \;\le\; b .
\]
For fixed $T_M$, $I_{\mathrm{tile}}$ increases monotonically with $T_N$ and adjacent column blocks of $W$ cap $T_N \le b$. Thus, choosing the widest legal tile $T_N = b$ gives the best-case cache intensity for block size $b$. A narrower tile has strictly lower intensity. Even if $T_M$ were made arbitrarily large, $I_{\mathrm{tile}}$ can never exceed $b$: each 2-byte element loaded from $X$ is multiplied by at most $T_N \le b$ columns of $W$ ($2\,T_N$ FLOPs), so the ceiling is $b$ FLOP per byte regardless of $T_M$.

\paragraph{Register budget and warp count.} Both A100 and H100 provide 65,536 (64K) 32-bit registers per SM with a hard ceiling of 255 registers per thread. Exceeding 255 spills registers to local memory. Because each thread also needs registers for pointers, prefetched index vectors, matrix fragments, and pipeline state, our autotuner limits the estimated FP32 accumulator count for a single projection to 128 per thread, $T_M T_N / (32 \times \mathrm{num\_warps}) \le 128$. With 4 warps (128 threads), the accumulator holds at most 16,384 floats (e.g.\ $256 \times 64$ or $128 \times 128$). With 8 warps (256 threads), it holds at most 32,768 floats, allowing the autotuner to choose $512 \times 64$ at $b = 64$ on H100 and $256 \times 128$ at $b = 128$ on both cards. More warps do nothing to rescue small blocks: $256 \times 16$ uses only 32 accumulator registers per thread at 4 warps and is still algebraically trapped below $b = 16$ FLOP/byte.

\begin{table}[htbp]
  \centering
  \small
  \setlength{\tabcolsep}{4.5pt}
  \begin{tabular}{ccccccc}
    \toprule
    & \multicolumn{3}{c}{A100, 50\% prefill (\x{} dense)} & \multicolumn{3}{c}{H100, 50\% prefill (\x{} dense)} \\
    Block $b$ & chosen tile & $I_{\mathrm{tile}}$ & pred.\ / meas. & chosen tile & $I_{\mathrm{tile}}$ & pred.\ / meas. \\
    \midrule
    16 & $256 \times 16$ (4w) & 15.1 & 1.62 / 1.96 & $256 \times 16$ (4w) & 15.1 & 2.62 / 4.08 \\
    32 & $256 \times 32$ (4w) & 28.4 & 0.86 / 0.85 & $256 \times 32$ (4w) & 28.4 & 1.39 / 1.47 \\
    64 & $256 \times 64$ (4w) & 51.2 & 0.50 / 0.59 & $512 \times 64$ (8w) & 56.9 & 0.69 / 0.84 \\
    128 & $256 \times 128$ (8w) & 85.3 & 0.50 / 0.57 & $256 \times 128$ (8w) & 85.3 & 0.50 / 0.73 \\
    \bottomrule
  \end{tabular}
  \caption{Autotuned tiles (warp count in parentheses), their L2 cache intensities
  $I_{\mathrm{tile}}$ (FLOP/byte), and the resulting runtime estimate
  $0.5 \times \max(1, B_{\mathrm{L2}}^{\mathrm{cuBLAS}} / I_{\mathrm{tile}})$ at 50\%
  sparsity ($B_{\mathrm{L2}}^{\mathrm{cuBLAS}} \approx 49$ on A100, $79$ on H100), set
  beside the measured Qwen3-1.7B prefill gate times from the separate block-size sweep in
  Table~\ref{tab:sweep8b} (0.84 and 0.73 on H100 blocks 64 and 128, vs.\ 0.87 and 0.74 in
  Figure~\ref{fig:sparsity} and Table~\ref{tab:perproduct}).}

  \label{tab:roofline}
\end{table}

Table~\ref{tab:roofline} compares these L2 estimates with the measured prefill gate times from Table~\ref{tab:sweep8b}. At 50\% sparsity, blocks of size 16 and 32 are slower than dense on the H100, and block size 16 is nearly 2\x{} slower on the A100. The L2 model underestimates the runtime of the smallest H100 tile but helps explain the gap between the two cards at $b = 64$: on A100, $I_{\mathrm{tile}} = 51.2$ already clears $B_{\mathrm{L2}}^{\mathrm{cuBLAS}} \approx 49$, so moving to $b = 128$ barely helps (0.59 to 0.57), whereas on H100 even an 8-warp $512 \times 64$ tile ($56.9$) still sits below $B_{\mathrm{L2}}^{\mathrm{cuBLAS}} \approx 79$, so $b = 128$ ($85.3$) reduces relative runtime further (0.84 to 0.73).

\section{Hardware and software}
\label{app:repro}

All main measurements were run on NVIDIA A100-SXM4-80GB and NVIDIA H100 80GB HBM3 GPUs using PyTorch 2.15.0 (CUDA 13.2 build), Triton 3.9.0, and the cuSPARSELt library bundled with PyTorch, with bf16 weights and activations and fp32 accumulation. All H100 results were collected on one machine, and A100 results span three machines (prefill products and the block-size study on the first, decode and 2:4 comparisons on the second, and the ablation ladder on the third).

Because individual products take only 0.02--1\,ms, short bursts after an idle pause are biased in opposite directions on the two GPUs: an A100 runs roughly 24\% slower for 200--400\,ms after idling, whereas an H100 runs roughly 12\% faster for the first 100\,ms before settling. Synchronizing after each call also exposes 0.07--0.11\,ms of per-launch Python overhead for Triton against 0.02--0.04\,ms for cuBLAS, which is why we warm each card for 400\,ms and replay paired CUDA graphs in alternation.

\end{document}